%% file: main.tex
\documentclass[letterpaper]{article} 
\usepackage{aaai2027}  
\usepackage[hyphens]{url}  
\usepackage{graphicx} 
\usepackage{natbib}  
\usepackage{caption} 
\usepackage{algorithm}
\usepackage{algorithmic}

\usepackage{newfloat}
\usepackage{listings}
\DeclareCaptionStyle{ruled}{labelfont=normalfont,labelsep=colon,strut=off} 
\floatstyle{ruled}
\newfloat{listing}{tb}{lst}{}
\floatname{listing}{Listing}

\usepackage{booktabs}

\usepackage[utf8]{inputenc} 
\usepackage[T1]{fontenc}    
\usepackage{url}            
\usepackage{booktabs}       
\usepackage{amsfonts}       
\usepackage{nicefrac}       
\usepackage{microtype}      
\usepackage{xcolor}         
\usepackage{amsmath}
\usepackage{amssymb}
\usepackage{mathtools}
\usepackage{amsthm}
\usepackage{multirow}

\usepackage{microtype}
\usepackage{graphicx}
\usepackage{subcaption}
\usepackage{booktabs} 
\usepackage{multirow}
\usepackage{makecell}
\usepackage{natbib}
\usepackage{algorithm}
\usepackage{algorithmic}
\newtheorem{lemma}{Lemma}
\newtheorem*{diffusionlemma}{Lemma~\ref{lem:diffusion-aware-membership}}
\usepackage{booktabs}
\usepackage{multirow}
\usepackage{graphicx}

\title{Towards Membership Inference on the Pretraining Data of\\ Diffusion Language Models}
\author{
    Yuanhong Huang\textsuperscript{\rm 1}\equalcontrib,
    Huili Wang\textsuperscript{\rm 2}\equalcontrib,
    Yufeng Ma\textsuperscript{\rm 1},
    Yi Luo\textsuperscript{\rm 1},
    Tao Qi\textsuperscript{\rm 1}\thanks{Corresponding author. E-mail: taoqi.qt@gmail.com.}
}
\affiliations{
    \textsuperscript{\rm 1}Beijing University of Posts and Telecommunications\\
    \textsuperscript{\rm 2}Tsinghua University
}

\begin{document}

\maketitle

\begin{abstract}

Diffusion language models (DLMs) generate text through iterative masked-token denoising and have emerged as a promising alternative to autoregressive language models (ARLMs).
Like ARLMs, DLMs may memorize sensitive or copyrighted training data, creating an urgent need for practical auditing methods.
However, to the best of our knowledge, no prior work has investigated pretraining membership inference for DLMs.
To address this gap, we present DL-MIA, the first systematic framework for pretraining membership inference in DLMs.
Our key insight is that DLM pretraining jointly shapes token preferences across sequence positions and denoising steps, yielding discriminative spatiotemporal membership signals.
DL-MIA first selects salient tokens that capture distinctive, memorization-relevant content and then models the temporal evolution of their preferences relative to syntactically compatible alternatives. 
Moreover, we instantiate DL-MIA under both gray- and black-box settings by extracting observable positional and temporal signals for practical membership inference.
Experiments across three DLMs and two datasets show that DL-MIA consistently achieves the highest AUC and reveals memorization behaviors unique to DLMs.
Code, data and appendix are available at \url{https://github.com/wanghl21/DL-MIA}.


\end{abstract}


\input{src/introduction}

\input{src/relatedwork}
\input{src/method}
\input{src/experiment}

\input{src/conclusion}

\bibliography{src/reference}
\clearpage
\input{src/appendix}


\end{document}

%% file: src/introduction.tex
\section{Introduction}

Diffusion language models (DLMs) reformulate text generation as an iterative denoising process rather than sequential next-token prediction, which have recently attracted increasing attention~\cite{ye2025dream,nie2025llada,sahoo2024simple}.
However, training these models also relies on large-scale pretraining corpora, raising concerns about data privacy and copyright infringement
~\cite{sag2023copyright,carlini2021extracting,karamolegkou2023copyright}.
Membership inference attacks (MIAs) provide a principled approach for auditing whether specific samples were used during model training
~\cite{shokri2017membership,hu2022membership,carlini2022membership}.
Thus, MIAs tailored to DLMs become a promising direction for auditing their pretraining data and identifying potential data risks.




Despite its importance, this problem remains largely unexplored, and the most relevant studies mainly focus on detecting fine-tuning data of DLMs.
These methods typically compare the behavior of a fine-tuned target model with that of its original pretrained model, which serves as a reference. 
For example, SAMA~\cite{chen2026membership} detects fine-tuning members by comparing the reconstruction behaviors of the target and reference models under multiple masking configurations.
However, this target-reference paradigm is not applicable to pretraining-data inference. 
It is infeasible to obtain an otherwise identical reference model trained without the suspected pretraining samples, as doing so would require prohibitively expensive retraining. 
Moreover, pretraining corpora are typically much larger and more diverse than fine-tuning datasets, diluting the influence of individual samples on the model and making membership detection substantially more challenging.

MIAs targeting the pretraining data of autoregressive language models (ARLMs) are also relevant but cannot be directly transferred to DLMs~\cite{zhang2025minkimprovedbaselinedetecting,xie-etal-2024-recall}.
These methods typically exploit the observation that models assign lower losses to training samples and infer membership from loss-based features. This is practical for ARLMs because their training objective, $\min_\theta -\sum_i \log p_\theta(x_i \mid \mathbf{x}_{<i})$, directly corresponds to the next-token probabilities available at inference time.
In contrast, DLMs reconstruct masked tokens from corrupted sequences under bidirectional and stochastic contexts ($\min_\theta - \mathbb{E}_{\mathcal{M}} \sum_{i \in \mathcal{M}} \log p_{\theta,i}(x_i \mid \mathbf{x}_{\setminus \mathcal{M}})$), with optimization signals distributed across different masking patterns and denoising trajectories.
Consequently, no single sequence-level loss directly captures the membership signal of a sample, limiting the applicability of ARLM-oriented MIA methods in DLMs. 
Similarly, despite sharing a diffusion formulation, MIAs developed for image diffusion models are difficult to transfer because of substantial differences in data modality and denoising architecture~\cite{duan2023diffusion,kongefficient}.
Thus, detecting the pretraining data of DLMs remains an open and challenging problem.

To address this challenge, we exploit a defining property of DLMs: pretraining jointly shapes token distributions across sequence positions and diffusion steps, allowing membership information to emerge from both positional patterns and temporal evolution.
Building on this insight, we propose {DL-MIA}, a diffusion-aware membership inference framework to detect the pretraining data of diffusion language models.
Specifically, DL-MIA first identifies semantically salient tokens along the positional dimension to capture the most distinctive and memorization-relevant content of each sample. 
It then compares these tokens against syntactically compatible alternatives and models the evolution of their preference distributions across denoising steps. 
Finally, under both gray-box and black-box settings, DL-MIA extracts the corresponding observable features and aggregates these positional and temporal preference signals for detection.
Experiments on three DLMs and two datasets show that DL-MIA achieves the highest AUC in every evaluated configuration, exceeding the best baseline in each configuration by up to 17.27 percentage points.
Our contributions are threefold:

\noindent (1) To the best of our knowledge, we present the first  systematic study of membership inference targeting the {pretraining data} of diffusion language models, 
tackling a critical privacy gap that has remained unexplored in this rapidly emerging field.
    
\noindent (2) We propose a unified framework that captures fine-grained membership signals across both positional and temporal perspectives, supporting gray- and black-box access settings.

\noindent (3) Experiments conducted on two benchmarks across three diffusion language models demonstrate that DL-MIA achieves effective, robust, and generalizable performance.

%% file: src/relatedwork.tex
\section{Related Work}

\noindent\textbf{MIAs on Autoregressive Language Models.}
Existing methods typically exploit token-level likelihood statistics, based on the observation that training samples tend to contain fewer low-probability tokens.
Min-K\% Prob~\cite{shi2024detecting} averages the likelihoods of the
least probable tokens, while Min-K\%++~\cite{zhang2025minkimprovedbaselinedetecting}
improves robustness through probability normalization.
ReCaLL~\cite{xie-etal-2024-recall} and
Con-ReCall~\cite{wang-etal-2025-con} instead measure changes in
conditional likelihood under additional or contrastive contexts.
However, these methods fundamentally rely on left-to-right token
prediction and therefore do not directly apply to DLMs, which generate
text through iterative bidirectional denoising.

\noindent\textbf{MIAs on Diffusion Models for Image Generation.}
Many MIA methods on diffusion models focus
on image generation. These methods infer membership from reconstruction
or denoising losses~\cite{matsumoto2023membership,zhai2024membership},
measure the consistency between reverse denoising trajectories and the
forward diffusion posterior~\cite{duan2023diffusion}, or optimize the
initialization to better expose memorized samples~\cite{kongefficient}.
However, these approaches largely rely on continuous pixel- or
latent-space reconstruction signals, which do not naturally transfer
to the discrete and semantically structured token space of DLMs.

\noindent\textbf{MIAs on Diffusion Models for Text Generation.}
Several recent studies investigate MIAs for DLMs, but mainly focus on fine-tuning data.
SAMA~\cite{chen2026membership} probes multiple masking configurations and aggregates target--reference reconstruction gaps to isolate memorization introduced during fine-tuning.
JUMP~\cite{jun2026jump} improves the efficiency of this paradigm through joint masking and uncertainty modeling.
However, these methods rely on an off-the-shelf pretrained reference model to define fine-tuning membership, an assumption that does not hold for pretraining-data inference.
In contrast, our method can infer the membership of pretraining data within DLMs, a more challenging setting due to the weaker memorization of pretraining samples.

%% file: src/method.tex
\section{Methods}
\begin{figure*}[t]
    \centering
    \includegraphics[width=1\linewidth]{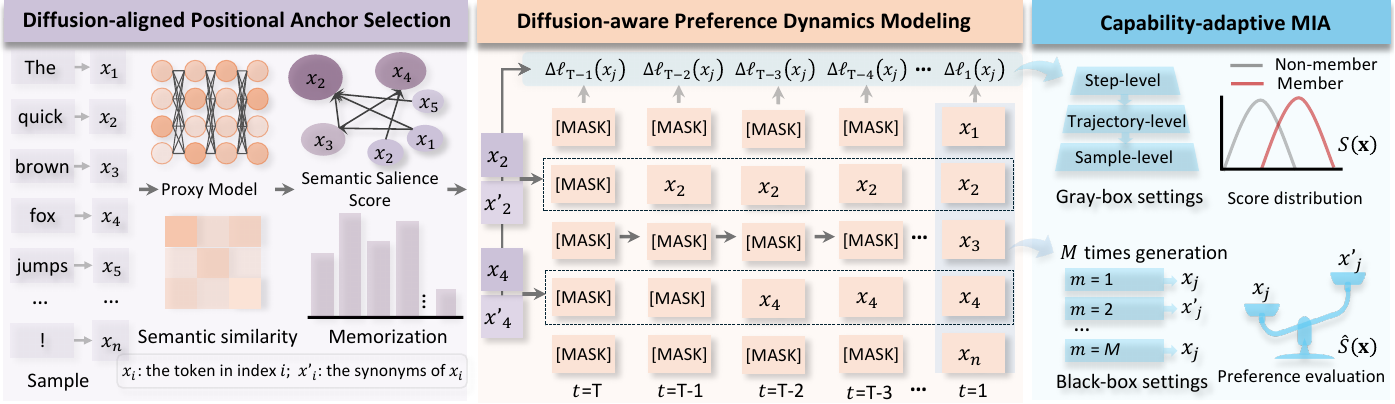
    }
    \caption{Overview of DL-MIA for pretraining-data membership inference, including three mechanisms: diffusion-aligned positional anchor selection, diffusion-aware preference dynamics modeling, and capability-adaptive membership inference.}
    \label{fig:main}
\end{figure*}

\begin{figure*}[t]
     \centering
    \includegraphics[width=1.0\linewidth]{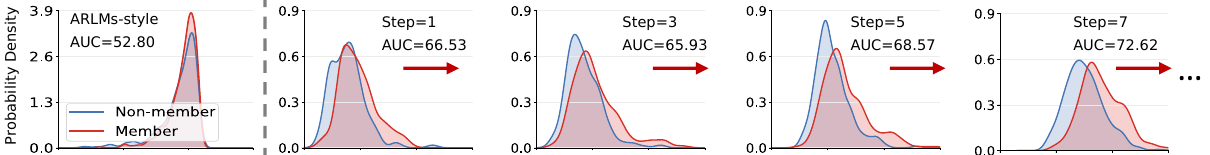}
    \caption{
    Likelihood distribution of member and non-member samples across denoising steps, based on LLaDA-2.0-Mini and Wikipedia. Results show that the each denoising step can provide much membership signals than ARLM-style likelihood scoring.
    }
    \label{fig:score}
\end{figure*}
\subsection{Adversarial Assumptions} 
\label{sec:adversarial}
We consider two adversarial settings based on the level of access to the target diffusion language model $\mathcal{D}_{\theta}$.
In both settings, the attacker $\mathcal{A}$ aims to determine whether a given text sequence $\mathbf{x}$ was included in the training process of $\mathcal{D}_{\theta}$.

\noindent\textbf{Gray-box setting}.
In this setting, the attacker $\mathcal{A}$ has limited access to the model’s prediction outputs during the denoising process.
Specifically, $\mathcal{A}$ can obtain token-level prediction scores or confidence values at selected masked positions.

\noindent\textbf{Black-box setting}.
In this setting, the attacker $\mathcal{A}$ can only query the target diffusion language model $\mathcal{D}_{\theta}$ with input prompts and observe the final generated or reconstructed text.
No information about intermediate denoising steps, token-level confidences, or internal model states is available.



\subsection{Insights and Method Overview}

We study membership inference attacks on DLMs by explicitly exploiting their defining characteristic: text generation proceeds through a reverse diffusion process that produces a sequence of intermediate prediction distributions across denoising steps.
Unlike ARLMs, DLMs repeatedly predict masked tokens under evolving bidirectional contexts, revealing both where memorization appears among token positions and how it persists from individual denoising steps to the complete trajectory.
Based on this observation, DL-MIA selects semantically salient tokens as positional anchors and measures, at each step, the model’s preference for each original token over a compatible alternative. Members are expected to exhibit larger and more persistent preference margins. We aggregate these step-level signals into trajectory-level evidence and derive membership scores according to the attacker’s access. 
The following lemma gives conditions under which an assumed preference gap over a fixed-context baseline persists under diffusion probing for the same sample.


\begin{lemma}[Diffusion context preference transfer bound]
\label{lem:diffusion-aware-membership}
Let $\mathbf{x}=(x_1,\ldots,x_n)$ be a candidate sequence, $\mathcal{I}$
the set of selected token positions, and $x'_i$ an alternative to $x_i$ at
position $i\in\mathcal{I}$. Define the token preference margin under context $C$ as $g_i(C)
=
\log
\frac{p_{\theta,i}(x_i\mid C)}
     {p_{\theta,i}(x'_i\mid C)}$,
where $p_{\theta,i}(\cdot\mid C)$ is the model's token distribution at position $i$.
Let $Q_t$ denote the training-time diffusion context distribution for
predicting $x_i$ at denoising step $t$, and $R_t$ the context distribution induced by
reverse-diffusion probing. Let $C_i^{\mathrm{fix}}$ be the fixed context
obtained by masking position $i$ in $\mathbf{x}$ and leaving all other
tokens unchanged. Let $\delta_{C_i^{\mathrm{fix}}}$ denote the point mass
concentrated at the fixed context $C_i^{\mathrm{fix}}$.

Assume that the expected preference margin under training-time contexts
exceeds the fixed-context margin by at least $\Delta_{\mathrm{mem}}>0$:
\begin{equation}
\mathbb{E}_{C\sim Q_t}[g_i(C)]
\ge \mathbb{E}_{C\sim \delta_{C_i^{\mathrm{fix}}}}[g_i(C)]
+\Delta_{\mathrm{mem}}.
\end{equation}
Let $d(P,Q)=\sup_A |P(A)-Q(A)|$ be the total variation distance, with
$A$ ranging over events in the context space. Assume that
$d(R_t,Q_t)\le\epsilon_D$ and that the expected margin satisfies
the Lipschitz bound
\begin{equation}
\left|\mathbb{E}_{C\sim R_t}[g_i(C)]
-\mathbb{E}_{C\sim Q_t}[g_i(C)]\right|
\le L_g d(R_t,Q_t),
\end{equation}
where $L_g$ bounds the change in expected margin per unit of total
variation distance. It follows that
\begin{equation}
\mathbb{E}_{C\sim R_t}[g_i(C)]-g_i(C_i^{\mathrm{fix}})
\ge \Delta_{\mathrm{mem}}-L_g\epsilon_D.
\end{equation}
The expected margin under diffusion probing exceeds the fixed-context
margin when $\Delta_{\mathrm{mem}}>L_g\epsilon_D$.
\end{lemma}

Building on this insight, we exploit two complementary dimensions of DLM memorization.
Spatially, memorization is unevenly distributed across token positions, with linguistically salient and semantically informative tokens carrying stronger sample-specific signals than function words. 
Temporally, the model preferences for these tokens evolve throughout reverse diffusion, providing richer evidence than a single-step prediction. 
Thus, as shown in Fig.~\ref{fig:main}, we propose a diffusion-aware membership inference framework for detecting pretraining data of DLMs, comprising three core mechanisms.

\subsection{Diffusion-aligned Positional Anchor Selection}

To capture where memorization evidence appears within a sequence, we identify semantically salient token positions and use them as positional anchors. 
Unlike ARLMs, which assign token importance in a position-wise and causal manner, DLMs are trained to reconstruct masked tokens using bidirectional contextual information. As a result, token importance in DLMs is inherently a global property rather than a locally defined one.
Motivated by this observation, we draw inspiration from PageRank~\cite{bianchini2005inside} and propose a diffusion-aligned method for estimating anchor salience that naturally aligns with the bidirectional conditioning mechanism of DLMs.

Specifically, given an input sequence $\mathbf{x} = (x_1, \ldots, x_n)$, we employ a pretrained sentence encoder (e.g., Bge) as a proxy model to obtain contextualized token representations $\{\mathbf{h}_i\}_{i=1}^{n}$.
Based on the averaged attention weights across all heads and layers, we construct a token-level semantic graph $\mathcal{G} = (\mathcal{V}, \mathcal{E})$, where each node corresponds to a token and the edge from node $u$ to node $v$ has weight $w_{uv}=\bar{a}_{uv}$.
This graph captures global semantic interactions among tokens within the sentence.
We apply the PageRank algorithm over the constructed graph to estimate the semantic salience of each token. The semantic salience score $r_i$ for token $x_i$ is computed as $  r_i = \alpha 
    {\textstyle \sum_{u \neq i} } \frac{w_{ui}}  {\textstyle \sum_{v} w_{uv}}r_u + (1 - \alpha)\frac{1}{n},$
where $\alpha$ is the damping factor.
Intuitively, a token receives a high score if it is semantically related to other important tokens, reflecting its central role in the sentence representation.

We select the positions of the top-$K$ tokens by semantic salience to form
the anchor index set $\mathcal{I}\subseteq\{1,\ldots,n\}$. This model-agnostic
selection captures global semantic importance and applies to both
gray-box and black-box settings. For each $i\in\mathcal{I}$, we
construct a syntactically compatible synonym or near-synonym $x_i'$.
Comparing the model's preference for $x_i$ and $x_i'$ within the same
diffusion context helps distinguish evidence of memorization from
preferences that arise from general language modeling under that shared context.

\subsection{Diffusion-aware Preference Dynamics Modeling}

To exploit memorization signals in DLMs, we propose a hierarchical, diffusion-aware framework that models preference dynamics at multiple levels of the denoising process. 
Specifically, we track reconstruction preferences at masked salient anchors throughout the reverse diffusion trajectory, extracting step-wise membership signals and aggregating them along the trajectory to capture persistent memorization patterns. This hierarchical design characterizes memorization at multiple granularities, ranging from individual denoising steps to complete diffusion trajectories.

To simulate the diffusion process, we initialize the input as a fully masked sequence $\mathbf{x}^{(T)}$ and let the model progressively reconstruct it through reverse denoising.
At each step $t\in \{T,\ldots,1\}$, the model predicts a token distribution
$p_{\theta,i}(\cdot\mid\mathbf{x}^{(t)})$ for each masked position $i$.
Before the final scoring step, we rank the positions by the probabilities assigned to their original tokens under the current denoising context:
\begin{equation}
    \mathcal{U}^{(t)} = \operatorname{TopK}_{i\in\mathcal{C}^{(t)}}\!\left(p_{\theta,i}(x_i\mid\mathbf{x}^{(t)}), k_t\right),
    \label{eq:unmask-positions}
\end{equation}
where $\mathcal{C}^{(t)}$ contains the still-masked non-anchor positions and $k_t$ is the number of positions to unmask at step $t$.
For $i\in \mathcal{U}^{(t)}$, we restore the original token, $x_i^{(t-1)} = x_i$, and leave all other positions unchanged.

\noindent\textbf{Step-wise Preference Signal.} 
Scoring is restricted to anchors, which remain masked throughout. Restored tokens serve only as context.
At each denoising step $t$ and anchor position $i\in\mathcal{I}$, we compute the negative log probabilities of the original token $x_i$ and its alternative $x'_i$:
\begin{equation}
    \ell_{t,i}(x_i) = -\log p_{\theta,i}(x_i\mid\mathbf{x}^{(t)}),
    \quad
    \ell_{t,i}(x'_i) = -\log p_{\theta,i}(x'_i\mid\mathbf{x}^{(t)}).
\end{equation}
We define the step-wise signal as $\Delta\ell_t(i)=\ell_{t,i}(x'_i)-\ell_{t,i}(x_i)$, where a positive value indicates a stronger preference for the original token at step $t$, suggesting memorization.

\noindent\textbf{Trajectory-level Signal Aggregation.}
Rather than relying on a single denoising step, we aggregate the step-wise signals over the entire reverse diffusion trajectory.
For each anchor position $i\in\mathcal{I}$, we define the trajectory-level membership signal $\mathcal{T}(i)=\frac{1}{T}\sum_{t=1}^{T}\Delta\ell_t(i)$.
This aggregation captures persistent reconstruction preferences while suppressing step-specific noise, yielding a multi-granular membership signal characteristic of diffusion language models.


\subsection{Capability-adaptive Membership Inference}
To accommodate different adversarial access levels, we design a capability-adaptive membership inference framework that instantiates distinct membership scores under different observation scenarios.
Depending on whether the attacker can observe token-level prediction scores or only final generated texts, we instantiate the same underlying diffusion-based probing principle into two complementary scoring mechanisms. This design allows membership signals to be amplified and extracted from either internal denoising probabilities or observable reconstruction behaviors, enabling robust and unified membership inference across different access scenarios.

\noindent\textbf{Gray-box Membership Inference.} 
In the gray-box setting, the attacker has access to token-level prediction scores along the denoising trajectory. We therefore instantiate membership inference by directly aggregating hierarchical diffusion signals.
Specifically, we aggregate the trajectory-level scores of all salient positions into a sequence-level signal as the gray-box membership score:
$S(\mathbf{x})=\mathcal{F}(\{\mathcal{T}(i)\mid i\in\mathcal{I}\})$, where $\mathcal{F}(\cdot)$ denotes an aggregation function.
This formulation combines step-wise reconstruction preferences with
trajectory-level persistence, yielding a fine-grained and discriminative
membership score for the target sequence.

\noindent\textbf{Black-box Membership Inference.}
In the black-box setting, the attacker can only observe final reconstructed outputs without access to token-level scores. We therefore compute the membership score by aggregating outputs across $M$ reconstruction runs.
Each query provides the surrounding text and asks the model to fill a masked anchor by choosing between the original token and its alternatives.
Let $\hat{\mathbf{x}}^{(m)}$ denote the final token sequence returned by the $m$-th reconstruction run. We define the black-box membership score as $\hat{S}(\mathbf{x})
= \mathcal{F}\!\left(
\left\{
\frac{1}{M} \textstyle\sum_{m=1}^{M}\mathbb{I}\!\left[\hat{x}_i^{(m)}=x_i\right]
\;\middle|\;i\in\mathcal{I}
\right\}
\right),$
where $M$ is the number of independent reconstructions and $\mathbb{I}[\cdot]$ is the indicator function. This score measures the consistency of token reconstruction across multiple stochastic generations, thereby serving as an observable proxy for the hidden denoising preferences induced by memorization.

%% file: src/experiment.tex
\begin{table*}[ht]
\centering

\small
\setlength{\tabcolsep}{2pt}

\begin{tabular}{c c|ccc|ccc|ccc}
\toprule[1.2pt]
\multicolumn{2}{c|}{Model}
& \multicolumn{3}{c|}{LLaDA}
& \multicolumn{3}{c|}{LLaDA-2.0-Mini}
& \multicolumn{3}{c}{Dream}  \\
\cmidrule(lr){1-2}
\cmidrule(lr){3-5}
\cmidrule(lr){6-8}
\cmidrule(lr){9-11}
Dataset & Method
& AUC & TPR@5\% & TPR@10\%
& AUC & TPR@5\% & TPR@10\%
& AUC & TPR@5\% & TPR@10\% \\
\midrule

\multirow{7}{*}{\rotatebox[origin=c]{90}{Wikipedia}}

& SAMA$^{*}$
& 47.26$_{\pm 2.87}$ & 2.32$_{\pm 1.21}$ & 5.13$_{\pm 2.45}$
& 46.24$_{\pm 2.92}$ & 4.52$_{\pm 1.65}$ & 7.42$_{\pm 2.72}$
& 40.17$_{\pm 2.86}$ & 2.45$_{\pm 1.22}$ & 3.67$_{\pm 1.66}$ \\

&Min-K\% Prob
& 48.28$_{\pm 2.92}$ & 2.36$_{\pm 1.31}$ & 5.64$_{\pm 2.60}$
& 52.80$_{\pm 2.91}$ & 6.65$_{\pm 2.30}$ & 11.79$_{\pm 3.47}$
& 40.77$_{\pm 2.92}$ & 2.30$_{\pm 1.13}$ & 3.51$_{\pm 1.37}$ \\

& Min-K\%++
& 56.67$_{\pm 2.84}$ & 9.03$_{\pm 3.08}$ & 13.65$_{\pm 2.75}$
& 52.47$_{\pm 2.86}$ & 6.19$_{\pm 3.01}$ & 14.63$_{\pm 4.10}$
& 48.56$_{\pm 2.88}$ & 2.56$_{\pm 1.32}$ & 4.88$_{\pm 2.19}$ \\

& Con-ReCall
& 46.88$_{\pm 2.89}$ & 6.96$_{\pm 2.37}$ & 10.70$_{\pm 2.58}$
& 50.70$_{\pm 2.92}$ & 4.75$_{\pm 2.15}$ & 8.34$_{\pm 2.31}$
& 62.32$_{\pm 2.73}$ & 8.83$_{\pm 3.23}$ & 16.36$_{\pm 3.86}$ \\

& SecMI
& 45.47$_{\pm 2.86}$ & 1.74$_{\pm 1.37}$ & 5.42$_{\pm 2.32}$
& 48.46$_{\pm 2.92}$ & 2.86$_{\pm 1.28}$ & 4.31$_{\pm 2.07}$
& 55.88$_{\pm 2.81}$ & 6.85$_{\pm 2.49}$ & 11.90$_{\pm 3.68}$ \\

& PIA
& 47.25$_{\pm 2.72}$ & 4.43$_{\pm 2.13}$ & 8.68$_{\pm 2.40}$
& 49.92$_{\pm 2.87}$ & 4.41$_{\pm 2.46}$ & 10.69$_{\pm 3.18}$
& 50.88$_{\pm 2.83}$ & 4.95$_{\pm 2.47}$ & 11.63$_{\pm 3.68}$ \\


& \textbf{DL-MIA$_g$}
& \textbf{66.93}$_{\pm 2.69}$
& \textbf{13.66}$_{\pm 4.06}$
& \textbf{22.57}$_{\pm 4.92}$
& \textbf{70.07}$_{\pm 2.69}$
& \textbf{17.42}$_{\pm 5.05}$
& \textbf{28.68}$_{\pm 5.31}$
& \textbf{71.18}$_{\pm 2.54}$
& \textbf{19.81}$_{\pm 4.59}$
& \textbf{29.89}$_{\pm 4.88}$ \\

\midrule

\multirow{7}{*}{\rotatebox[origin=c]{90}{WikiBook}}

& SAMA$^{*}$
& 43.94$_{\pm 2.86}$ & 0.90$_{\pm 1.09}$ & 4.84$_{\pm 2.73}$
& 48.09$_{\pm 2.82}$ & 3.78$_{\pm 1.42}$ & 6.52$_{\pm 2.76}$
& 47.24$_{\pm 2.90}$ & 3.61$_{\pm 1.84}$ & 5.19$_{\pm 1.98}$ \\

& Min-K\% Prob
 & 43.88$_{\pm 2.84}$ & 1.19$_{\pm 1.28}$ & 5.56$_{\pm 2.50}$
& 50.65$_{\pm 2.87}$ & 4.90$_{\pm 2.52}$ & 9.43$_{\pm 2.92}$
& 45.69$_{\pm 3.01}$ & 3.96$_{\pm 1.70}$ & 5.64$_{\pm 1.92}$ \\

& Min-K\%++
& 40.43$_{\pm 2.98}$ & 3.89$_{\pm 1.72}$ & 6.92$_{\pm 2.19}$
& 52.19$_{\pm 2.78}$ & 5.71$_{\pm 2.39}$ & 12.49$_{\pm 3.43}$
& 42.09$_{\pm 2.80}$ & 4.41$_{\pm 1.62}$ & 7.13$_{\pm 2.20}$ \\

& Con-ReCall
& 56.07$_{\pm 2.89}$ & 7.65$_{\pm 3.39}$ & 16.65$_{\pm 3.65}$
& 49.80$_{\pm 2.77}$ & 3.61$_{\pm 2.03}$ & 8.11$_{\pm 2.73}$
& 56.00$_{\pm 2.93}$ & 2.51$_{\pm 1.75}$ & 7.10$_{\pm 2.45}$ \\

& SecMI
& 50.17$_{\pm 2.95}$ & 0.44$_{\pm 0.62}$ & 1.99$_{\pm 1.30}$
& 44.08$_{\pm 2.85}$ & 1.49$_{\pm 0.99}$ & 3.28$_{\pm 1.58}$
& 52.10$_{\pm 2.89}$ & 0.14$_{\pm 0.43}$ & 1.92$_{\pm 1.49}$ \\

& PIA
& 48.89$_{\pm 2.92}$ & 2.30$_{\pm 1.16}$ & 4.44$_{\pm 2.09}$
& 46.43$_{\pm 2.93}$ & 3.48$_{\pm 1.49}$ & 6.99$_{\pm 2.90}$
& 52.20$_{\pm 2.93}$ & 2.50$_{\pm 1.57}$ & 8.84$_{\pm 3.97}$ \\


& \textbf{DL-MIA$_g$}
& \textbf{60.46}$_{\pm 2.77}$
& \textbf{9.29}$_{\pm 2.55}$
& 13.78$_{\pm 4.02}$
& \textbf{57.92}$_{\pm 2.76}$
& \textbf{8.49}$_{\pm 2.57}$
& \textbf{12.84}$_{\pm 3.31}$
& \textbf{59.40}$_{\pm 1.44}$
& \textbf{7.32}$_{\pm 2.36}$
& \textbf{13.06}$_{\pm 3.29}$ \\

\bottomrule[1.1pt]
\end{tabular}
\caption{Membership inference performance across DLMs under the \textbf{gray-box} setting.
DL-MIA achieves the highest mean AUC for each model and dataset. We remark that, SAMA requires paired pretrained reference and fine-tuned target models, which are unavailable in this pretraining-data setting. We implement a reference-free variant, SAMA$^*$, by removing the calibration step.
}
\label{tab:gray_box}
\end{table*}

\begin{table*}[ht]
\centering

\small
\setlength{\tabcolsep}{2pt}

\begin{tabular}{c c|ccc|ccc|ccc}
\toprule[1.2pt]
\multicolumn{2}{c|}{Model}
& \multicolumn{3}{c|}{LLaDA}
& \multicolumn{3}{c|}{LLaDA-2.0-Mini}
& \multicolumn{3}{c}{Dream} \\
\cmidrule(lr){1-2}
\cmidrule(lr){3-5}
\cmidrule(lr){6-8}
\cmidrule(lr){9-11}
Dataset & Method
& AUC & TPR@5\% & TPR@10\%
& AUC & TPR@5\% & TPR@10\%
& AUC & TPR@5\% & TPR@10\% \\
\midrule

\multirow{6}{*}{\rotatebox[origin=c]{90}{Wikipedia}}
& BLEU
& 44.24$_{\pm 2.83}$ & 2.08$_{\pm 1.63}$ & 6.67$_{\pm 2.88}$
& 51.44$_{\pm 2.96}$ & 5.32$_{\pm 2.43}$ & 10.63$_{\pm 3.16}$
& 52.85$_{\pm 2.86}$ & 6.42$_{\pm 2.56}$ & 12.12$_{\pm 3.59}$ \\

& N-gram
& 50.24$_{\pm 1.17}$ & 5.45$_{\pm 2.21}$ & 10.46$_{\pm 2.23}$
& 49.73$_{\pm 0.92}$ & 4.46$_{\pm 1.78}$ & 9.48$_{\pm 1.72}$
& 50.14$_{\pm 1.57}$ & 5.26$_{\pm 2.04}$ & 10.07$_{\pm 3.10}$ \\

& Edit Distance
& 42.14$_{\pm 2.85}$ & 2.10$_{\pm 1.86}$ & 6.30$_{\pm 2.07}$
& 49.06$_{\pm 2.87}$ & 4.62$_{\pm 2.00}$ & 8.41$_{\pm 2.78}$
& 53.08$_{\pm 2.87}$ & 3.36$_{\pm 2.18}$ & 9.56$_{\pm 3.26}$ \\

& Embed Distance
& 42.82$_{\pm 2.88}$ & 1.69$_{\pm 1.58}$ & 6.76$_{\pm 2.98}$
& 50.79$_{\pm 2.90}$ & 3.73$_{\pm 2.08}$ & 9.95$_{\pm 3.70}$
& 51.69$_{\pm 2.96}$ & 4.12$_{\pm 1.99}$ & 9.54$_{\pm 3.20}$ \\

& PETAL
& 57.91$_{\pm 2.81}$ & 13.79$_{\pm 3.55}$ & 19.39$_{\pm 3.58}$
& 59.17$_{\pm 2.91}$ & 13.21$_{\pm 3.46}$ & 19.04$_{\pm 3.40}$
& 60.47$_{\pm 2.73}$ & 15.91$_{\pm 5.68}$ & 25.30$_{\pm 3.43}$ \\

& \textbf{DL-MIA$_b$}
& \textbf{69.87}$_{\pm 2.58}$ & \textbf{21.91}$_{\pm 5.82}$ & \textbf{32.09}$_{\pm 4.55}$
& \textbf{70.29}$_{\pm 2.58}$ & \textbf{17.15}$_{\pm 5.12}$ & \textbf{29.83}$_{\pm 5.05}$
& \textbf{69.01}$_{\pm 2.65}$ & 10.86$_{\pm 5.53}$ & \textbf{26.09}$_{\pm 6.61}$ \\

\midrule

\multirow{6}{*}{\rotatebox[origin=c]{90}{WikiBook}}
& BLEU
& 44.75$_{\pm 2.75}$ & 2.72$_{\pm 1.37}$ & 5.84$_{\pm 2.95}$
& 46.05$_{\pm 2.86}$ & 3.32$_{\pm 1.82}$ & 6.98$_{\pm 2.33}$
& 45.55$_{\pm 2.82}$ & 1.44$_{\pm 1.28}$ & 5.61$_{\pm 2.73}$ \\

& N-gram
& 49.53$_{\pm 1.12}$ & 4.17$_{\pm 2.01}$ & 9.10$_{\pm 2.14}$
& 48.76$_{\pm 0.97}$ & 2.95$_{\pm 1.49}$ & 7.58$_{\pm 1.89}$
& 47.45$_{\pm 1.32}$ & 2.02$_{\pm 1.23}$ & 5.34$_{\pm 2.26}$ \\

& Edit Distance
& 46.32$_{\pm 2.90}$ & 1.58$_{\pm 1.39}$ & 5.12$_{\pm 2.43}$
& 44.76$_{\pm 2.94}$ & 3.78$_{\pm 2.34}$ & 7.62$_{\pm 2.19}$
& 47.83$_{\pm 2.93}$ & 2.27$_{\pm 1.72}$ & 7.49$_{\pm 3.55}$ \\

& Embed Distance
& 48.00$_{\pm 2.87}$ & 3.10$_{\pm 1.77}$ & 7.09$_{\pm 2.61}$
& 45.24$_{\pm 2.99}$ & 5.76$_{\pm 2.33}$ & 8.90$_{\pm 2.28}$
& 47.34$_{\pm 2.95}$ & 3.22$_{\pm 1.72}$ & 7.33$_{\pm 2.71}$ \\

& PETAL
& 43.31$_{\pm 2.87}$ & 2.04$_{\pm 1.13}$ & 5.72$_{\pm 3.10}$
& 45.29$_{\pm 2.84}$ & 2.04$_{\pm 1.55}$ & 5.86$_{\pm 2.87}$
& 47.95$_{\pm 2.91}$ & 3.71$_{\pm 1.84}$ & 7.85$_{\pm 2.83}$ \\

& \textbf{DL-MIA$_b$}
& \textbf{61.90}$_{\pm 2.76}$ & \textbf{5.20}$_{\pm 2.39}$ & \textbf{10.99}$_{\pm 4.42}$
& \textbf{55.88}$_{\pm 2.93}$ & \textbf{6.25}$_{\pm 2.80}$ & \textbf{11.92}$_{\pm 3.63}$
& \textbf{56.54}$_{\pm 2.94}$ & \textbf{7.48}$_{\pm 3.07}$ & \textbf{15.98}$_{\pm 4.58}$ \\

\bottomrule[1.1pt]
\end{tabular}
\caption{Membership inference performance across different diffusion
language models under the \textbf{black-box} setting.}
\label{tab:black-box}
\end{table*}


\begin{figure*}[ht]
    \centering
    \includegraphics[width=1.\linewidth]{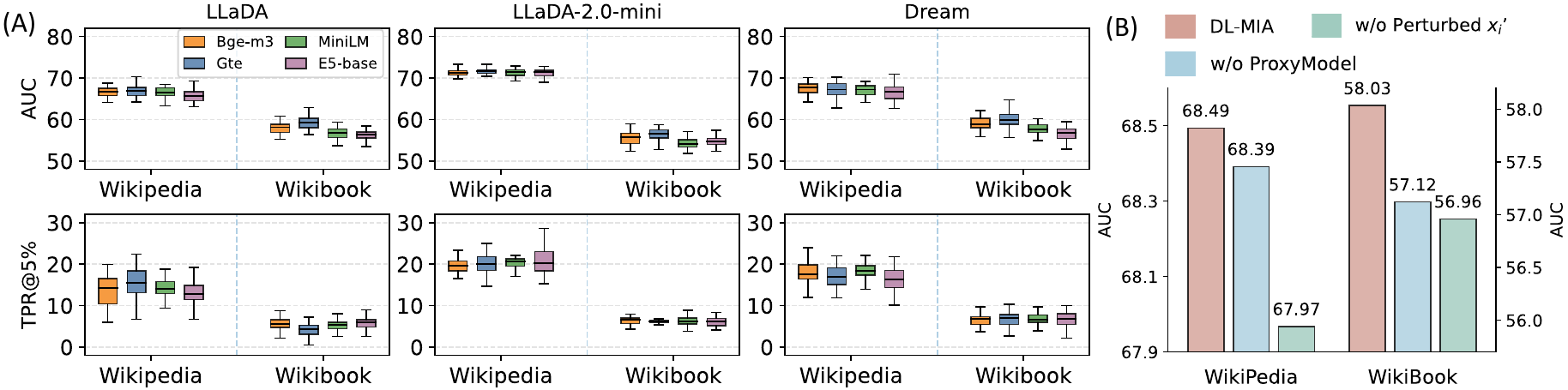}
    \caption{
    (A) Performance of DL-MIA under different proxy models across multiple diffusion language models and datasets, demonstrating minimal sensitivity to proxy model selection. (B) Ablation study of DL-MIA.}
    \label{fig:proxy_model}
\end{figure*}

\begin{figure*}[ht]
    \centering
    \includegraphics[width=1.\linewidth]{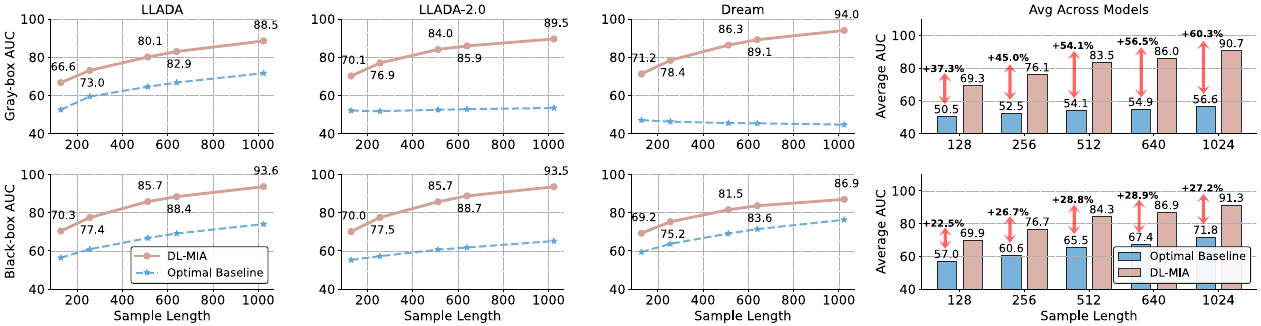}
    \caption{Performance of DL-MIA and the optimal baseline, (gray-box: Min-K\%++, black-box: PETAL), across data lengths.}
    \label{fig:length}
\end{figure*}

\section{Experiments}

\subsection{Experimental Setup}
\noindent\textbf{Models and Datasets.}
We evaluate DL-MIA on three representative DLMs and two benchmark datasets to assess its effectiveness under realistic auditing scenarios.
Specifically, we consider three publicly available diffusion language models as targets: {LLaDA}~\cite{nie2025llada}, {Dream}~\cite{ye2025dream}, and {LLaDA-2.0-Mini}~\cite{LLaDA20_techreport}, which cover different architectural designs and model scales.
Following standard MIA protocols~\cite{dubinski2024towards}, we construct two benchmarks: {Wikipedia} and {WikiBook}.
Section~4 of the Dream report~\cite{ye2025dream} lists Dolma v1.7~\cite{soldaini-etal-2024-dolma} as a pretraining source.
The model authors confirmed the pretraining corpora for LLaDA and LLaDA-2.0-Mini.
We selected non-member samples from the same pretraining source, restricting them to texts published after the release of each evaluated checkpoint.
To assess whether distribution differences distinguish members from non-members, we trained blind classifiers.
The classifiers achieved test AUCs of 0.492 on WikiBook and 0.508 on Wikipedia, indicating no detectable distribution-based separation.


\noindent\textbf{Baseline Methods.}
We compare DL-MIA with representative gray-box and black-box
MIAs from ARLMs,
image diffusion models, and diffusion language models.
For ARLMs, we include Min-K\% Prob~\cite{shi2024detecting},
Min-K\%++~\cite{zhang2025minkimprovedbaselinedetecting}, and
Con-ReCall~\cite{wang-etal-2025-con}, which derive membership signals
from token-level likelihoods or their variations under contrasting
contexts. We further evaluate PIA~\cite{kongefficient} and
SecMI~\cite{duan2023diffusion}, two diffusion-specific attacks originally
designed for image generation models, to assess their transferability
to discrete language diffusion.
SAMA~\cite{chen2026membership} infers fine-tuning membership via target--reference reconstruction gaps. Since paired reference models are unavailable in our pretraining setting, we omit reference calibration and report the target-only variant as SAMA$^*$.
Under black-box access, we include PETAL~\cite{he2025towards}
and continuation-based baselines using lexical or semantic similarity measures for membership inference. See Appendix~\ref{App:datasets} for details.

\noindent\textbf{Experimental Configuration.} 
We consider both gray-box and black-box attack settings, denoted as DL-MIA$_g$ and DL-MIA$_b$, respectively. Unless otherwise specified, the proxy model used in the main experiments is bge-m3~\cite{bge-m3}.
Unless otherwise specified, we use $M{=}2$ reconstruction runs with $T{=}42$ denoising steps per run. We assess sensitivity to these settings and separately examine how pooling scores across token positions affects AUC (Appendix~\ref{App:Aggregation}).
We evaluate MIA performance using AUC as the primary metric and report TPR@n\%FPR to measure attack effectiveness under low false-positive regimes, which are particularly relevant for practical privacy auditing in real-world scenarios.

\subsection{Performance Evaluation}
\textbf{Results in gray-box setting.}
We compare gray-box membership inference methods across different DLMs
in Table~\ref{tab:gray_box}. First, MIAs originally developed for ARLMs
show limited effectiveness when directly applied to DLMs. Methods based
on next-token likelihoods or sequential confidence scores generally
achieve AUCs close to random guessing, together with low true positive
rates under low false-positive regimes. This suggests that memorization
in DLMs is not localized to individual predictions, but distributed
across iterative denoising trajectories, making ARLM-specific signals
largely uninformative.
Second, image-diffusion MIAs such as SecMI and PIA also transfer poorly
to DLMs. These methods rely primarily on reconstruction signals defined
in continuous pixel or latent spaces, whereas text lies in a discrete
and semantically structured token space, where small token changes may
cause non-local semantic variations that are not well captured by
continuous distance metrics.
Third, DL-MIA achieves the highest mean AUC for all six model--dataset
pairs, exceeding the best baseline in each pair by 3.40--17.27
percentage points. At a 5\% false-positive rate, DL-MIA also achieves
the highest mean true-positive rate for all six pairs. By exploiting
diffusion-specific denoising dynamics and focusing on semantically
informative tokens, DL-MIA extracts stronger and more stable membership
signals under gray-box access. These results demonstrate that effective
membership inference on DLMs requires attack signals aligned with their
iterative diffusion process across successive denoising steps.

\noindent\textbf{Results in black-box setting.}
We further evaluate black-box MIA methods under restricted access to diffusion language models, where only generated text outputs are observable (Table~\ref{tab:black-box}).
First, heuristic black-box attacks based on surface-level text similarity, such as n-gram overlap, edit distance, or BLEU scores, exhibit weak discriminative power in this setting.
These methods generally produce AUCs close to 50\%, indicating limited ability to distinguish member samples from non-members based solely on lexical similarity.
Second, advanced black-box approaches PETAL~\cite{he2025towards} against ARLMs occasionally outperform naive baselines, their effectiveness varies significantly across model architectures and datasets, suggesting limited robustness.
This instability further highlights the challenge of inferring membership from black-box outputs when diffusion models generate diverse yet semantically plausible responses.
Third, DL-MIA achieves the highest black-box AUC across all evaluated configurations without access to internal model signals.
These results indicate that the membership cues exploited by DL-MIA can be reliably extracted without  access to model internals.
The single-anchor query format maps to deployed fill-in-the-middle interfaces such as Mercury's (Appendix~\ref{app:restoration-query-cost}).


\begin{figure*}[ht]
    \centering
    \includegraphics[width=1.\linewidth]{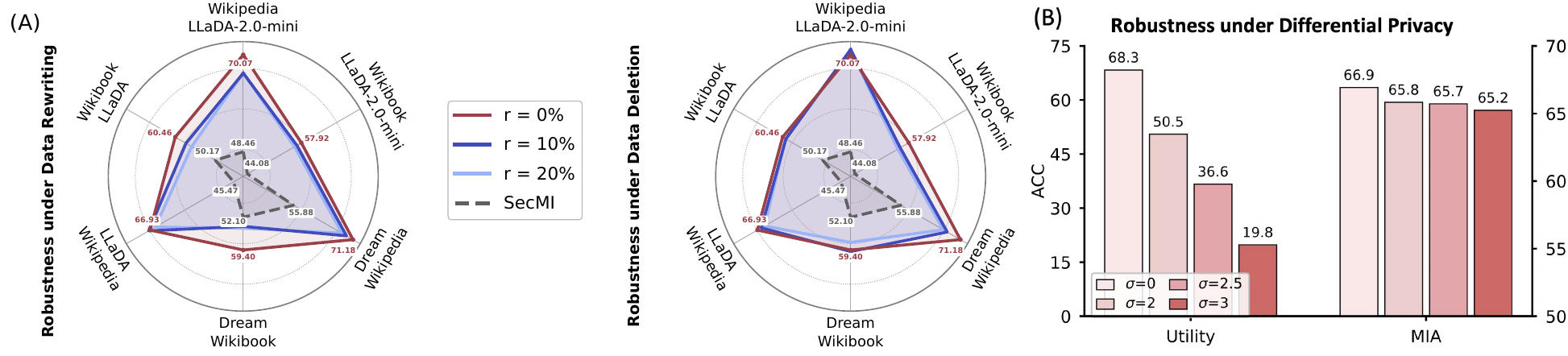}
   \caption{Robustness of DL-MIA. (A) Performance under data rewriting and deletion attacks at varying attack ratios $r$, compared with SecMI without attack. DL-MIA remains superior even under strong attacks, demonstrating its robustness. (B) Performance against models with differential privacy. DL-MIA remains effective, while differential privacy seriously degrades model utility.
   }
    \label{fig:Robustness}
\end{figure*}

\begin{figure}
    \centering
    \includegraphics[width=0.99\linewidth]{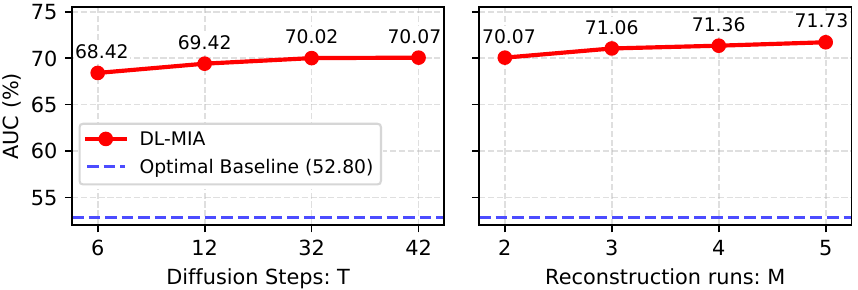}
    \caption{AUC by diffusion steps $T$ and runs $M$.}
    \label{fig:Sensitivity}
\end{figure}



\subsection{Algorithm Analysis}
\noindent\textbf{Generalization Evaluation.} 
We replace the proxy model used by DL-MIA with different alternatives to analyze the source of its effectiveness (Fig.~\ref{fig:proxy_model} (A)).
The text embedding models differ in capacity, training objectives, and embedding geometry (Appendix~\ref{app:proxychoice}).
The results show that DL-MIA achieves consistently strong performance across almost all proxy models. This limited sensitivity to the choice of proxy model indicates that the effectiveness of DL-MIA does not hinge on any particular embedding architecture.
Importantly, the consistent effectiveness across all proxy models indicates that the advantage of DL-MIA arises primarily from its diffusion-aligned salient token selection mechanism and diffusion-aware membership memorization signal analysis, rather than reliance on any specific proxy.

\noindent\textbf{Ablation study.} 
We conduct an ablation study to examine the effectiveness of important components in DL-MIA, with results shown in Fig.~\ref{fig:proxy_model} (B).
First, removing the PageRank-based token importance modeling consistently degrades attack performance, as reflected by clear reductions in AUC.
This indicates that modeling global token interactions is critical for identifying content-bearing tokens that dominate memorization behavior in diffusion language models.
Second, disabling the comparison of synonym preference also leads to a noticeable performance drop.
This demonstrates that token-level comparison across semantically equivalent alternatives is essential for exposing subtle membership signals that are otherwise masked by diffusion noise.
Overall, the results confirm that both components play indispensable roles in effective membership inference on diffusion language models.

\noindent\textbf{Sensitivity Analysis.}
DL-MIA already outperforms the best baseline at the smallest denoising step count tested, and its AUC increases with both the number of steps per run and the number of reconstruction runs (Fig.~\ref{fig:Sensitivity}).
First, increasing the number of denoising steps from 6 to 42 raises AUC from 68.42\% to 70.07\%. Most of this gain is reached by 32 steps, at which point AUC is 70.02\%. Additional steps sample reconstruction preferences at more points along the same trajectory.
Second, increasing the number of reconstruction runs from two to five raises AUC from 70.07\% to 71.73\%, with gains at every increment. Each additional run contributes a separate trajectory for the same input. The two sweeps thus show gains from collecting evidence both within and across trajectories.
Overall, the default configuration of 42 steps and two runs captures both sources of evidence and reaches 70.07\% AUC, 17.27 percentage points above the best gray-box baseline used in the sensitivity comparison.

\noindent\textbf{Performance across Sample Length.}
DL-MIA's AUC increased with sequence length, reaching 94.0\% on inputs longer than 1000 tokens (Fig.~\ref{fig:length}). The strongest baselines showed smaller or less consistent gains, sometimes plateauing or declining. Across the evaluated length groups, DL-MIA drew greater benefit from longer inputs than the strongest baselines in the gray-box and black-box settings.

\subsection{Robustness Evaluation}
\noindent\textbf{Robustness on data processing.} We evaluate DL-MIA under two common forms of input perturbation: semantic rewriting and token deletion. For semantic rewriting, we replace entities with synonyms to alter surface-level expressions while preserving grammatical fluency and approximate semantics. For token deletion, we randomly remove an increasing proportion of tokens to simulate incomplete or corrupted inputs. Both transformations progressively weaken lexical and contextual membership cues.
As shown in Fig.~\ref{fig:Robustness}(A), DL-MIA remains stable and consistently outperforms baselines as perturbation strength increases. This robustness stems from aggregating reconstruction preferences across salient positions and denoising steps rather than relying on exact surface forms.

\noindent\textbf{Robustness on potential defense.} 
We further evaluate a differential privacy-inspired defense by perturbing the reconstruction preference scores with Gaussian or Laplace noise. For each noise type, we consider static, increasing, and decreasing schedules across the denoising trajectory. A static schedule keeps the noise scale constant, whereas the two varying schedules shift stronger perturbations toward the later or earlier stages of reconstruction, respectively. Under the assumptions of our privacy analysis, adding Gaussian noise to the released scores with standard deviations of $2$, $2.5$, and $3$ gives corresponding $\epsilon$ bounds of $139.7$, $99.1$, and $75.5$ at $\delta=10^{-5}$.
We measure utility by final-answer accuracy on GSM8K benchmark.
As shown in Fig.~\ref{fig:Robustness}(B), the injected noise leads to a decline in task accuracy, whereas MIA performance exhibits little change. These results suggest that DL-MIA's membership signals remain robust to noise.

%% file: src/conclusion.tex
\section{Conclusion}
We propose DL-MIA, a diffusion-specific membership inference framework that exploits the reverse diffusion process of diffusion language models to reveal pretraining memorization. By introducing diffusion-aligned salient token selection and hierarchical diffusion-aware memorization modeling, DL-MIA captures membership evidence across denoising steps, trajectories, and entire sequences. Furthermore, we propose a capability-adaptive inference framework that unifies gray-box and black-box attacks, enabling robust membership inference across heterogeneous access scenarios. Extensive experiments on three representative DLMs and two benchmarks demonstrate the effectiveness and robustness of DL-MIA across diverse settings, while highlighting diffusion language models as an important and previously underexplored privacy risk surface that warrants systematic auditing.

\section{Acknowledgments}
This work is supported by the National Natural Science Foundation of China under Grant 62622203, 62502044, and Research Initiation Project for Introduced Talents of BUPT under Grant number 2025KYQD11.

During the preparation of this manuscript, we used LLMs for language polishing, grammar checking, assistance with manuscript drafting, and code development. We reviewed and take full responsibility for all content in the final manuscript.

%% file: src/appendix.tex
\appendix
\setcounter{secnumdepth}{1}
\part*{Appendix}


\section*{Limitations}

Experimental results show that DL-MIA performs better on longer sequences, as richer trajectory-level signals are available, while its effectiveness may degrade on short texts with limited denoising evidence. Its performance may also be affected in highly specialized domains where constructing reliable semantic perturbations via synonyms is difficult.

\section{Preliminaries: Diffusion Language Models}

A diffusion language model (DLM) defines a sequence of latent variables
$\{\mathbf{x}^{(t)}\}_{t=0}^{T}$, where $\mathbf{x}^{(0)}=\mathbf{x}$ denotes the original text sequence and $\mathbf{x}^{(T)}$ is a fully corrupted sequence.
The forward diffusion process progressively injects noise by independently masking tokens according to a schedule that sets the masking probability at each diffusion step:
\begin{equation}
 q(\mathbf{x}^{(t)} \mid \mathbf{x}^{(t-1)}) = \prod_{i=1}^{n} q(x_i^{(t)} \mid x_i^{(t-1)}),
\end{equation}
where each token $x_i^{(t)}$ is either preserved from the preceding step or replaced by the special \texttt{[MASK]} token used to mark a corrupted position.

The neural model $p_\theta$ parameterizes the reverse transition from the current noisy sequence to the preceding diffusion state:
\begin{equation}
    p_\theta(\mathbf{x}^{(t-1)} \mid \mathbf{x}^{(t)}),
\end{equation}
which iteratively reconstructs the sequence from noisy inputs.
In practice, a Transformer predicts the original token distribution $p_{\theta,i}(\cdot\mid\mathbf{x}^{(t)})$ at each masked position $i$.

DLMs are commonly trained by minimizing a token-level reconstruction objective over randomly sampled diffusion steps:
\begin{equation}
\mathcal{L}_{\mathrm{DLM}} = 
\mathbb{E}_{t \sim \mathcal{U}(1,T)}
\left[
\sum_{i \in \mathcal{M}_t}
-\log p_{\theta,i}(x_i \mid \mathbf{x}^{(t)})
\right],
\end{equation}
where $\mathcal{M}_t$ denotes the set of masked positions at step $t$.
This objective encourages the model to recover masked tokens using both local and long-range contextual information.

Compared to autoregressive language models, diffusion language models reconstruct multiple tokens in parallel at each denoising step and repeatedly revisit the same sequence across the reverse diffusion trajectory.
This iterative denoising mechanism provides step-wise reconstruction signals that DL-MIA aggregates across the reverse diffusion trajectory.

\section{Theoretical Analysis}
\label{App:proof}
\begin{diffusionlemma}[Diffusion context preference transfer bound]
Let $\mathbf{x}=(x_1,\ldots,x_n)$ be a candidate sequence, $\mathcal{I}$ the set of selected token positions, and $x'_i$ an alternative to $x_i$ at position $i\in\mathcal{I}$. Let $Q_t$ denote the training-time diffusion context distribution for predicting $x_i$ at denoising step $t$ and $R_t$ the context distribution induced by reverse-diffusion probing. Let $C_i^{\mathrm{fix}}$ be the fixed context obtained by masking position $i$ in $\mathbf{x}$ and leaving all other tokens unchanged, and let $\delta_{C_i^{\mathrm{fix}}}$ be the point mass at this context. Define the token preference margin
$g_i(C)
    =
    \log
    \frac{p_{\theta,i}(x_i\mid C)}
    {p_{\theta,i}(x'_i\mid C)}$.
Assume that the expected preference margin under training-time contexts
exceeds the fixed-context margin by at least $\Delta_{\mathrm{mem}}>0$:
\begin{equation}
\mathbb{E}_{C\sim Q_t}[g_i(C)]
\ge \mathbb{E}_{C\sim \delta_{C_i^{\mathrm{fix}}}}[g_i(C)]
+\Delta_{\mathrm{mem}}.
\end{equation}
Let $d(P,Q)=\sup_A |P(A)-Q(A)|$ be the total variation distance, with
$A$ ranging over events in the context space. Assume that
$d(R_t,Q_t)\le\epsilon_D$ and that the expected margin satisfies
the Lipschitz bound
\begin{equation}
\left|\mathbb{E}_{C\sim R_t}[g_i(C)]
-\mathbb{E}_{C\sim Q_t}[g_i(C)]\right|
\le L_g d(R_t,Q_t),
\end{equation}
where $L_g$ bounds the change in expected margin per unit of total
variation distance. Then
\begin{equation}
\mathbb{E}_{C\sim R_t}[g_i(C)]-g_i(C_i^{\mathrm{fix}})
\ge \Delta_{\mathrm{mem}}-L_g\epsilon_D.
\end{equation}
The expected margin under diffusion probing exceeds the fixed-context
margin when $\Delta_{\mathrm{mem}}>L_g\epsilon_D$.
\end{diffusionlemma}

\begin{proof}
For notational simplicity, define the ideal training-aligned preference margin,
the diffusion-aware preference margin, and the fixed-context margin as
\[
    \Gamma_t^\star(i)
    =
    \mathbb E_{C\sim Q_t}[g_i(C)],
\]
\[
    \Gamma_t^{\mathrm{DLM}}(i)
    =
    \mathbb E_{C\sim R_t}[g_i(C)],
\]
and
\[
    \Gamma^{\mathrm{fix}}(i)
    =
    g_i(C_i^{\mathrm{fix}})
    =
    \log
    \frac{p_{\theta,i}(x_i\mid C_i^{\mathrm{fix}})}
    {p_{\theta,i}(x'_i\mid C_i^{\mathrm{fix}})} .
\]
The Lipschitz bound and $d(R_t,Q_t)\le\epsilon_D$ give
\[
    \left|
    \Gamma_t^{\mathrm{DLM}}(i)
    -
    \Gamma_t^\star(i)
    \right|
    \le
    L_g\epsilon_D,
\]
so
\[
    \Gamma_t^{\mathrm{DLM}}(i)
    \ge
    \Gamma_t^\star(i)-L_g\epsilon_D .
\]

By the assumed gap between the training-time and fixed-context margins,
\[
    \Gamma_t^\star(i)
    \ge
    \Gamma^{\mathrm{fix}}(i)
    +
    \Delta_{\mathrm{mem}} .
\]

Combining the above two inequalities yields
\[
    \Gamma_t^{\mathrm{DLM}}(i)
    \ge
    \Gamma_t^\star(i)-L_g\epsilon_D
    \ge
    \Gamma^{\mathrm{fix}}(i)
    +
    \Delta_{\mathrm{mem}}
    -
    L_g\epsilon_D .
\]
Let
\[
    \Delta_{\mathrm{ctx}}
    =
    \Delta_{\mathrm{mem}}-L_g\epsilon_D .
\]
When the assumed preference gap exceeds the margin loss bound,
i.e.,
\[
    \Delta_{\mathrm{mem}}>L_g\epsilon_D ,
\]
we have \(\Delta_{\mathrm{ctx}}>0\), and therefore
\[
    \Gamma_t^{\mathrm{DLM}}(i)
    \ge
    \Gamma^{\mathrm{fix}}(i)
    +
    \Delta_{\mathrm{ctx}} .
\]
\end{proof}

If the same lower bound applies to every selected token and denoising step,
it also bounds the difference between the averaged margins. For the set
$\mathcal{I}$ of positions included in the comparison, define
\[
    S_{\mathrm{DLM}}(\mathbf{x})
    =
    \frac{1}{|\mathcal{I}|T}
    \sum_{i\in\mathcal{I}}
    \sum_{t=1}^{T}
    \Gamma_t^{\mathrm{DLM}}(i),
\]
and
\[
    S_{\mathrm{fix}}(\mathbf{x})
    =
    \frac{1}{|\mathcal{I}|}
    \sum_{i\in\mathcal{I}}
    \Gamma^{\mathrm{fix}}(i),
\]
so that
\[
    S_{\mathrm{DLM}}(\mathbf{x})
    \ge
    S_{\mathrm{fix}}(\mathbf{x})
    +
    \frac{1}{|\mathcal{I}|T}
    \sum_{i\in\mathcal{I}}
    \sum_{t=1}^{T}
    \Delta_{\mathrm{ctx}} .
\]

\section{Experimental Setups}
\label{App:datasets}

\paragraph{Datasets.}
The first benchmark, Wikipedia, consists of member samples drawn from the training corpus Dolma~~\cite{soldaini-etal-2024-dolma} of the target models, while non-member samples are collected from disjoint Wikipedia articles that are excluded from training.
The second benchmark, {WikiBook}, combines textbooks, language-learning materials, science and technology references, etc., with member samples drawn from the training data and non-member samples obtained from held-out book texts exhibiting similar topical and stylistic distributions.
This design matches the broad domains of member and non-member samples, so the evaluation compares membership within similar topical and stylistic distributions.

\paragraph{Models.}
We evaluate three state-of-the-art diffusion language models that represent different design choices and scaling strategies.
Dream~~\cite{ye2025dream} is a diffusion language model that incorporates autoregressive-based initialization and context-adaptive noise rescheduling to improve training efficiency and generation quality. The model is trained at the billion-parameter scale and serves as an efficient baseline for diffusion-based text generation.
LLaDA~~\cite{nie2025llada} is a large-scale masked diffusion language model with approximately 8B parameters, trained from scratch using a denoising-based objective. It demonstrates strong scalability and competitive performance relative to autoregressive language models, benefiting from bidirectional context modeling and enhanced reverse reasoning capabilities.
LLaDA-2.0-Mini~~\cite{LLaDA20_techreport} further scales diffusion language modeling to approximately 16B parameters through a systematic autoregressive-to-diffusion conversion framework combined with a Warmup–Stable–Decay training paradigm. This model achieves performance comparable to strong autoregressive baselines and shows notable improvements on complex reasoning, coding, and agentic tasks.
\paragraph{Baseline Methods.}
In this appendix, we provide detailed descriptions of the baseline membership inference attacks used for comparison.
We evaluate DL-MIA against a diverse set of MIAs originally proposed for autoregressive language models and diffusion-based image generation models, under both gray-box and black-box access settings.

\noindent\textbf{Gray-box MIAs for autoregressive language models.}
We consider four established baselines.
 {Min-K\% Prob}~\cite{shi2024detecting} computes the average log-likelihood over the lowest $K\%$ conditional token probabilities, while  {Min-K\%++}~\cite{zhang2025minkimprovedbaselinedetecting} further normalizes token probabilities using Z-score normalization.
 {Loss}~\cite{yeom2018privacy} directly uses the training loss as the membership signal.
 {Con-ReCall}~\cite{wang-etal-2025-con} prepends member and non-member prefixes to the input sequence and infers membership based on the resulting log-likelihood differences.

\noindent\textbf{Gray-box MIAs for diffusion-based image models.}
We adopt  {SecMI}~\cite{duan2023diffusion}, which infers membership by aggregating posterior estimation errors of the forward diffusion process across timesteps, and  {PIA}~\cite{kongefficient}, which detects membership based on the model’s reconstruction behavior at the final denoising step ($t=0$).

\noindent\textbf{Gray-box MIAs for diffusion language models.}
SAMA~\cite{chen2026membership} infers fine-tuning membership from reconstruction-loss gaps
between a fine-tuned target DLM and its pretrained reference model
across multiple masking configurations.
For all three DLMs, we omit reference-model calibration and use only the
target model. Table~\ref{tab:gray_box} reports this variant as SAMA$^*$.

\noindent\textbf{Black-box MIAs.}
In the black-box setting, we compare against  {PETAL}~~\cite{he2025towards}, which approximates token-level confidence signals via semantic similarity between generated outputs and target tokens.
In addition, inspired by memorization-driven regeneration behavior, we design four heuristic baselines.
For each method, a prefix of the input sample is used as a prompt to generate a continuation, which is then compared with the original text using different similarity measures: {BLEU} ($n$-gram precision with length penalty), {$n$-gram overlap} (shared lexical patterns), {edit distance} (minimum character-level edits), and {embedding distance} (semantic similarity in embedding space).
\paragraph{Experimental Environment.}
All experiments were conducted on a high-performance computing server equipped with AMD EPYC processors and NVIDIA H20 GPUs.
Each GPU provides approximately 96 GB of memory.
All methods were implemented in Python 3.13 with PyTorch 2.8 as the primary deep learning framework.

\section{Gray-box Baseline Comparisons}
On LLaDA with Wikipedia, DL-MIA exceeds the strongest of the three controls, independent-mask probing, by 4.01 AUC points (Table~\ref{tab:gray_box_controls}).
DL-MIA also outperforms diffusion-native loss and single-step likelihood scoring under the same evaluation protocol and query budget.

\begin{table}[t]
    \centering
    \begin{tabular}{lr}
        \toprule
        Method & AUC (\%) \\
        \midrule
        Diffusion-native loss & 43.64 \\
        Independent-mask probing & 62.92 \\
        Single-step likelihood scoring & 62.82 \\
        DL-MIA & \textbf{66.93} \\
        \bottomrule
    \end{tabular}
    \caption{Gray-box membership inference on Wikipedia with LLaDA.}
    \label{tab:gray_box_controls}
\end{table}

\section{Aggregation Function Analysis}
\label{App:Aggregation}
To assess how pooling scores across token positions affects AUC, we compare mean, min, and max pooling with the aggregation used in DL-MIA (Table~\ref{tab:Aggregation}).
The three standard pooling methods differ by at most 0.70 percentage points, whereas the DL-MIA aggregation achieves an AUC of 70.07\%, 3.06 percentage points above mean pooling, the best of the three.

\begin{table}[h]
    \centering
 \small
   \begin{tabular}{c|cccc} \toprule
Aggregation & Mean & Min & Max &DL-MIA \\ \midrule
AUC & 67.01 & 66.94 & 66.31 & 70.07 \\
\bottomrule
    \end{tabular}
    \caption{Gray-box membership inference on Wikipedia with LLaDA-2.0-Mini using four token-score aggregation methods.}
    \label{tab:Aggregation}
\end{table}

\section{Proxy Model Choice}
\label{app:proxychoice}
To evaluate the robustness of DL-MIA with respect to the choice of proxy model, we consider four representative text embedding models with diverse architectures, capacities, and training objectives.
We first adopt bge-m3~\cite{bge-m3}, a versatile multilingual embedding model that supports dense, sparse, and multi-vector representations and can handle inputs ranging from short sentences to long documents (up to 8,192 tokens).
We further include GTE~\cite{li2023generaltextembeddingsmultistage}, a general-purpose embedding model trained via multi-stage contrastive learning on large-scale open-domain text pairs, which achieves strong performance on the MTEB benchmark despite its relatively compact size.
To assess the effect of lightweight proxy models, we also consider MiniLM~\cite{NEURIPS2020_3f5ee243}, a compact Transformer distilled from larger language models, offering competitive embedding quality with significantly fewer parameters.
Finally, we evaluate E5~\cite{wang2024textembeddingsweaklysupervisedcontrastive}, a general-purpose embedding model trained with weakly supervised contrastive learning, which demonstrates strong zero-shot and fine-tuned performance on standard retrieval benchmarks such as BEIR and MTEB.

\section{Controlled Training Exposure}
\label{app:controlled-exposure}
To test whether training exposure changes reconstruction of the same texts,
we formed two disjoint subsets of 100 samples each, $D_A$ and $D_B$, from the
LLaDA benchmark non-member set. Starting from the same LLaDA checkpoint, we
fine-tuned one copy on $D_A$ and another on $D_B$ for eight epochs each, yielding
$M_A$ and $M_B$, respectively. We evaluated both subsets on both checkpoints
using masked pseudo-perplexity (pseudo-PPL).
Lower masked pseudo-PPL indicates better prediction of the masked tokens and
is consistent with greater familiarity with the text presented during fine-tuning.

\begin{table}[t]
    \centering
    \small
    \begin{tabular}{lrr}
    \toprule
    Checkpoint & $D_A$ & $D_B$ \\
    \midrule
    $M_A$ (fine-tuned on $D_A$) & 2.78 & 4.03 \\
    $M_B$ (fine-tuned on $D_B$) & 3.95 & 2.80 \\
    \bottomrule
    \end{tabular}
    \caption{Masked pseudo-PPL under controlled training exposure. Lower values indicate better prediction of masked tokens in the evaluated text subsets.}
    \label{tab:controlled-exposure}
\end{table}

Each checkpoint assigned lower masked pseudo-PPL to the subset it had seen
during fine-tuning (Table~\ref{tab:controlled-exposure}). The results support a training-exposure effect beyond fixed differences
between the subsets in word frequency, collocations and the contextual predictability of the masked tokens.

\section{Anchor Selection and Lexical Alternatives}
\label{app:anchor-controls}
\paragraph{Alternative selection.}
We retrieve candidate synonyms from WordNet and use a large language model to
filter them for contextual fit and consistency with the original word sense.
Tokens without a valid alternative are excluded from perturbation and
contrastive scoring. In a separate analysis on LLaDA--Wikipedia, a large
language model categorized the alternatives by ambiguity. AUC was $64.62\%$,
$66.93\%$ and $66.25\%$ for low, medium and high ambiguity, respectively.
This comparison does not control for the relative frequencies of the original
and alternative tokens.

\paragraph{Anchor selection.}
On Wikipedia, PageRank yielded the highest AUC among the four anchor
selection rules tested for each of the three diffusion language models (Table~\ref{tab:anchor-selection}).

\begin{table}[t]
    \centering
    \small
    \setlength{\tabcolsep}{3pt}
    \begin{tabular}{lcccc}
    \toprule
    Model & PageRank & Random & Frequency & Confidence \\
    \midrule
    LLaDA & 66.93 & 62.34 & 63.26 & 62.89 \\
    LLaDA-2.0-Mini & 70.07 & 67.71 & 67.76 & 67.57 \\
    Dream & 71.18 & 65.03 & 64.77 & 64.52 \\
    \bottomrule
    \end{tabular}
    \caption{AUC on Wikipedia for four anchor selection rules.
    Confidence refers to the target model's prediction confidence.}
    \label{tab:anchor-selection}
\end{table}

\paragraph{Number of anchors.}
On Wikipedia, we varied the number of anchors from $K=1$ to $K=5$
(Table~\ref{tab:anchor-count}). The difference between the highest and
lowest AUC was 0.72 points for Dream and 0.51 points for LLaDA,
indicating stable performance from one to five anchors per input sequence.

\begin{table}[t]
    \centering
    \small
    \begin{tabular}{lccccc}
    \toprule
    Model & $K=1$ & $K=2$ & $K=3$ & $K=4$ & $K=5$ \\
    \midrule
    Dream & 70.64 & 70.78 & 70.54 & 70.96 & 71.26 \\
    LLaDA & 66.99 & 67.35 & 66.94 & 66.84 & 66.98 \\
    \bottomrule
    \end{tabular}
    \caption{AUC on Wikipedia for different numbers of anchors.}
    \label{tab:anchor-count}
\end{table}

\section{Token Restoration, Query Cost and Interface Requirements}
\label{app:restoration-query-cost}
\paragraph{Token restoration.}
On LLaDA--Wikipedia, restoring candidate tokens, model-predicted tokens or
random tokens yielded AUCs of $66.93\%$, $65.63\%$ and $63.69\%$,
respectively. The ranking therefore persisted above the random-token
condition when restoration used the model's own predictions, although the
highest AUC was obtained with candidate tokens.

\paragraph{Query cost.}
For one candidate, $M$ reconstruction requests with $T$ denoising steps
each require approximately $MT$ target-model forward passes, assuming one
pass per step. The $M$ requests count calls visible to the user; $MT$ is an
estimate of internal model evaluations rather than a count of API requests
or a measurement of the elapsed time for each reconstruction request.

\paragraph{Black-box interface.}
Black-box DL-MIA is applicable to existing DLM APIs that support
fill-in-the-middle (FIM) generation. Each query supplies the context around
one masked anchor and uses only the returned text. Mercury's FIM interface,
for example, takes a prefix and a suffix and returns the intervening
span.\footnote{Inception Platform documentation:
\url{https://docs.inceptionlabs.ai/capabilities/fim}.} The returned span is
free-form, whereas our experiments use a fixed set of lexical alternatives.
APIs with this input--output format can therefore support black-box DL-MIA
without exposing token probabilities or intermediate denoising states.

\section{Algorithm Overview of DL-MIA}
\label{App:codes}
DL-MIA is designed to perform membership inference specifically for diffusion language models by leveraging the unique properties of the denoising process. 
The algorithm systematically traces the diffusion trajectory of input samples, identifies salient tokens that contribute most to memorization, and aggregates membership signals across multiple steps and hierarchical levels. 
In Algorithm~\ref{alg:diffusion_mia}, we detail each component of DL-MIA and illustrate how they collectively enable reliable membership inference in this new paradigm.

\begin{algorithm}[h]
\caption{Pseudo-code of DL-MIA.}
\label{alg:diffusion_mia}
\textbf{Input}: 
Target diffusion language model $\mathcal{D}_\theta$; \\
Input sequence $\mathbf{x} = (x_1, \ldots, x_n)$; \\
Proxy encoder and number of anchors $K$; \\
Number of diffusion steps $T$; \\
Aggregation operator $\mathcal{F}(\cdot)$ \\
\textbf{Output}: Sample-level membership score $S(\mathbf{x})$
\begin{algorithmic}
\STATE \textbf{Step 1: Anchor selection and perturbation}
\STATE Build the token graph from the proxy encoder's averaged attention weights.
\STATE Set $\mathcal{I}$ to the indices of the top-$K$ tokens by PageRank score.
\FOR{each $i \in \mathcal{I}$}
    \STATE Generate a similar alternative $x_i'$ for $x_i$.
\ENDFOR
\STATE \textbf{Step 2: Initialize diffusion state}
\STATE Initialize $\mathbf{x}^{(T)} \leftarrow \texttt{[MASK]}^n$.
\STATE \textbf{Step 3: Progressive denoising and step-wise scoring}
\FOR{$t = T, T-1, \ldots, 1$}
    \STATE Compute $p_{\theta,i}(\cdot \mid \mathbf{x}^{(t)})$ at each masked position $i$.
    \STATE Set $\mathcal{U}^{(t)}$ using Eq.~\ref{eq:unmask-positions} for $t>1$; otherwise set it to $\varnothing$.
    \STATE Set $\mathbf{x}^{(t-1)} \leftarrow \mathbf{x}^{(t)}$.
    \FOR{each $i \in \mathcal{U}^{(t)}$}
        \STATE Set $x_i^{(t-1)} \leftarrow x_i$.
    \ENDFOR
    \FOR{each $i \in \mathcal{I}$}
        \STATE $\ell_{t,i}(x_i) \leftarrow -\log p_{\theta,i}(x_i \mid \mathbf{x}^{(t)})$
        \STATE $\ell_{t,i}(x'_i) \leftarrow -\log p_{\theta,i}(x'_i \mid \mathbf{x}^{(t)})$
        \STATE $\Delta\ell_t(i) \leftarrow \ell_{t,i}(x'_i) - \ell_{t,i}(x_i)$
    \ENDFOR
\ENDFOR
\STATE \textbf{Step 4: Trajectory-level aggregation}
\FOR{each $i \in \mathcal{I}$}
    \STATE $\mathcal{T}(i) \leftarrow \frac{1}{T}\sum_{t=1}^{T}\Delta\ell_t(i)$
\ENDFOR
\STATE $S(\mathbf{x}) \leftarrow \mathcal{F}(\{\mathcal{T}(i) \mid i \in \mathcal{I}\})$
\STATE \textbf{return} $S(\mathbf{x})$
\end{algorithmic}
\end{algorithm}